%% file: main.tex
\documentclass[journal]{IEEEtran}

\usepackage[T1]{fontenc}
\usepackage[utf8]{inputenc}
\usepackage{amsmath,amssymb}
\usepackage{booktabs}
\usepackage{graphicx}
\usepackage{xcolor}
\usepackage{cite}
\usepackage{url}
\usepackage{tikz}
\usetikzlibrary{arrows.meta,positioning,fit}
\usepackage{pgfplots}
\pgfplotsset{compat=1.16}

\newcommand{\game}{\emph{Civilization~VI}}

\begin{document}

\title{A Steel Torrent in the Renaissance: Learning Empire Development in Balanced Civilization~VI}

\author{Duowen~Chen and Ruimin~Li%
\thanks{This work has been submitted to the IEEE for possible publication. Copyright may be transferred without notice, after which this version may no longer be accessible.}%
\thanks{D.~Chen and R.~Li are with the Institute of Transportation Engineering, Department of Civil Engineering, Tsinghua University, Beijing 100084, China (e-mail: cdw23@mails.tsinghua.edu.cn; lrmin@tsinghua.edu.cn). \emph{(Corresponding author: Ruimin Li.)}}}

\markboth{IEEE Transactions on Games}{}

\maketitle

\input{sec/abstract}

\input{sec/intro}
\input{sec/related}
\input{sec/env}
\input{sec/method}
\input{sec/experiments}

\input{sec/human}
\input{sec/conclusion}

\bibliographystyle{IEEEtran}
\bibliography{refs}

\clearpage
\onecolumn
\input{sec/supplement}

\end{document}

%% file: sec/abstract.tex
\begin{abstract}
Competitive \game{} is played with community balance mods rather than the original rules.
AI research on the series, however, has so far evaluated language-model agents under the original rules, without a trained policy or a human baseline.
The mods balance the abilities of the civilizations and the starting positions of the players, which makes games comparable.
Under one such rule set, we study a development milestone of the middle-to-late game.
The player must field three tank armies and unlock the Totalitarianism civic in as few turns as possible.
We build a simulator that follows the rules of the modded game and use it for training.
A policy first imitates a hand-written rule teacher and is then improved by reinforcement learning.
On 100 maps not used in training, it reaches the goal on turn 75.9, 9.3 turns earlier than the teacher.
On a map created in the real game, four professional players who have competed in the Civilization World Cup reach the goal on turns 75 to 78.
The policy reaches it on turns 75 to 76 when it plays the real game.
On this goal, it thus approaches the level of professional players.
\end{abstract}

\begin{IEEEkeywords}
4X strategy games, Civilization, human baseline, imitation learning, reinforcement learning.
\end{IEEEkeywords}

%% file: sec/intro.tex
\section{Introduction}
\label{sec:intro}

\IEEEPARstart{C}{ivilization~VI} is a turn-based 4X (explore, expand, exploit, exterminate) strategy game.
Each player explores a map of hexagonal tiles, founds cities, and develops them into an empire.
The economy of an empire rests on several yields.
Science researches technologies, and culture researches civics.
Production builds districts, buildings, and units.
Gold buys tiles, units, and buildings, and it pays for unit upgrades.
Early choices compound, because a city founded early or a district placed well pays out for the rest of the game.
As a learning problem, the game is long and wide.
Skilled players reach the goal we study in about 80 turns, and less experienced players need longer.
Reaching it takes well over a thousand decisions.
The map is partly hidden, and most decisions pay off tens of turns later.

The game also has a competitive multiplayer scene.
Its main event, the Civilization World Cup (CWC), is a team tournament between player communities.\footnote{Tournament site: \url{https://civ6worldcup.com}; its mods are listed at \url{https://civ6worldcup.com/mods/}. All web sources were accessed in November 2026.}
Competitive games are not played with the original rules but with community balance mods.
The CWC uses Better Balanced Game (BBG) and Better Balanced Maps (BBM), and Chinese players use CCB (China Custom BBG), a fork of BBG.\footnote{Steam Workshop items 2865001760 (BBG~7.5.1), 3179425402 (BBM~1.39.5), and 3556314860 (CCB~1.8). An item is found at \url{https://steamcommunity.com/sharedfiles/filedetails/?id=} followed by its number.}
In the setting we train in, CCB and BBG differ very little.
The mods rebalance the abilities of the civilizations so that no civilization is clearly stronger than the others.
They also adjust the land around each starting position so that no player begins far behind.
Expert strategy is formed under these rules.

Tanks belong to the Modern era of the game.
Skilled players field armies of them around turn~80, when the game world has only reached the Renaissance.
The turn on which this steel torrent is ready is one of the recognized measures of how well a player has developed.

The \emph{Civilization} series has returned to AI research as a benchmark for long-horizon decision making~\cite{qi2024civrealm,wang2024digitalplayer,mcinroe2025terranova,chen2025voxdeorum,chen2026civbenchv,andrews2026civbench}.
Since 2024 this line of work has evaluated large language models (LLMs), and it reports that they do not play full games well.
Baselines make little progress~\cite{qi2024civrealm}, execution is delegated to the game's built-in AI~\cite{chen2025voxdeorum}, and agents do not carry out the plans they state~\cite{andrews2026civbench}.
In contrast, learned policies have reached professional level in other complex games~\cite{vinyals2019alphastar,berner2019dota,ye2020moba,oh2022bladesoul}.
This paper aims to train such a policy for \game{} and to compare it with professional players.
Three gaps stand in the way.

The first gap is the rule set.
Studies of the series use the original rules or an open-source clone, not the rules under which expert strategy is formed.
The balanced starting positions of the mods also matter for learning.
Under the original rules, the starting position can decide a race to develop (Section~\ref{sec:rules}).

The second gap is a human reference.
The agents in other games were judged against professional players.
No study of the series compares its agents with human players, and the most recent one lists this as a limitation~\cite{chen2026civbenchv}.

The third gap is the means to train.
Driven by a program, the game takes one to two minutes per turn, and its rules engine is closed.
Reinforcement learning (RL) needs millions of decisions, which cannot be collected in the game itself.
Agents for \emph{StarCraft~II} and \emph{Rocket League} were trained in hand-built models of those games~\cite{liu2022thoughtgame,pleines2022rocket}.
An economic 4X task is less forgiving, because exact costs, yields, and thresholds decide how early the goal is reached.

We address the three gaps within a narrow scope: one civilization, the CCB rule set, and the peaceful development phase of a team game.
The goal is to hold the \emph{Combustion} technology, the \emph{Totalitarianism} civic, and three tank armies on the earliest possible turn (Section~\ref{sec:task}).
Fig.~\ref{fig:overview} gives an overview.
Our contributions are:

\begin{figure}[t]
\centering
\begin{tikzpicture}[font=\footnotesize,
  box/.style={draw, rounded corners=1.5pt, align=center, inner sep=3pt, minimum height=9mm, text width=27mm},
  arr/.style={-{Stealth[length=1.8mm]}, semithick}]
\node[box] (game) {Real game\\\game{} + CCB};
\node[box, right=17mm of game] (sim) {Simulator};
\node[box, below=9mm of sim] (train) {Rule teacher $\rightarrow$\\imitation $\rightarrow$ RL};
\node[box, below=9mm of game] (live) {Policy plays the\\real game (executor)};
\node[box, below=9mm of live] (human) {Professional players\\on the anchor map};
\node[box, below=9mm of train] (eval) {100 test maps};
\draw[arr] (game) -- node[above]{rules, maps} node[below]{checks} (sim);
\draw[arr] (sim) -- node[right]{episodes} (train);
\draw[arr] (train) -- node[above]{policy} (live);
\draw[arr] (live) -- node[left]{actions} (game);
\draw[arr] (train) -- node[right]{policy} (eval);
\draw[arr, {Stealth[length=1.8mm]}-{Stealth[length=1.8mm]}] (live) -- node[left]{same map} (human);
\end{tikzpicture}
\caption{Overview of the simulator, training, and evaluation.}
\label{fig:overview}
\end{figure}
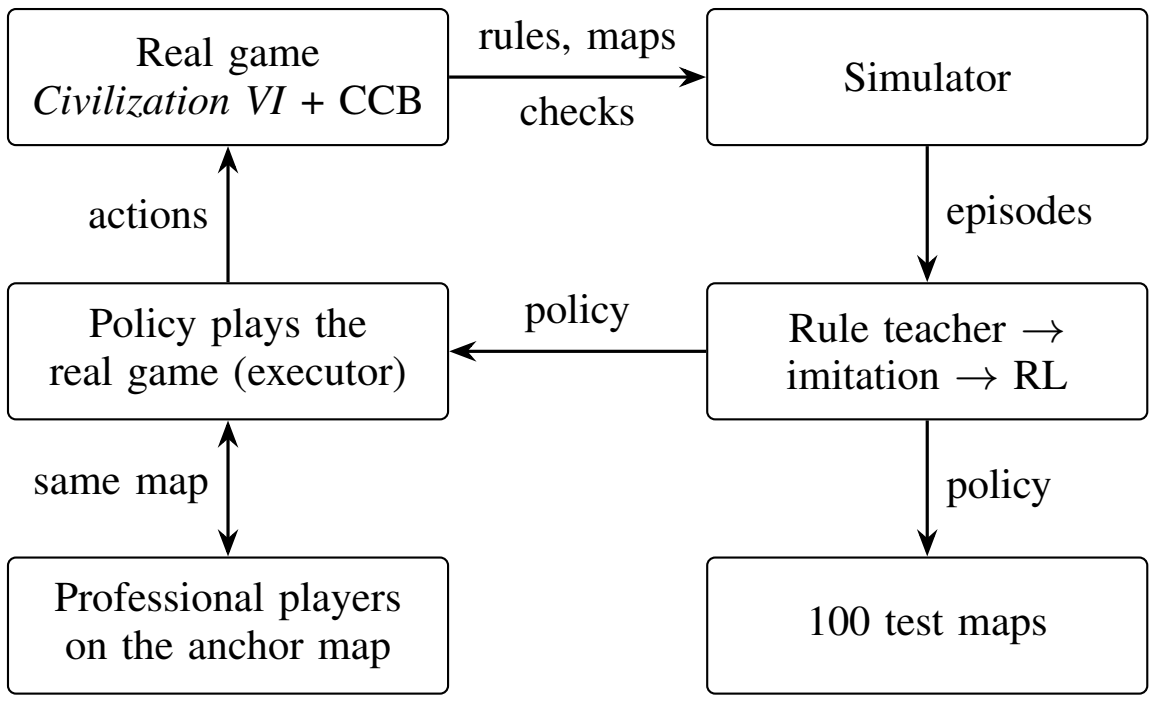

\begin{enumerate}
\item \textbf{A policy that approaches the level of professional players on this goal.}
A network imitates a hand-written rule teacher and is then fine-tuned by RL.
On 100 test maps, it reaches the goal 9.3 turns earlier than the teacher.
On a map created in the real game, it reaches the goal on turns 75 to 76, within the range of four professional players (75 to 78).
\item \textbf{A human expert baseline under balanced rules.}
Professional players who have competed in the CWC play the same map with the CCB mod set.
Their results show how far a learned policy is from expert play, a reference that studies of the series have lacked.
\item \textbf{A trainable simulator of \game{}.}
Its rules and maps come from the modded game's own data, and its remaining mechanics from tests in the real game.
The same agent can play in the simulator and in the real game, so one can be checked against the other.
\end{enumerate}

%% file: sec/related.tex
\section{Related Work}
\label{sec:related}

\subsection{AI for the Civilization Series}

Early work learned single components of play.
In \emph{Civilization~IV}, Q-learning replaced the scripted choice of city sites~\cite{wender2008civ4}.
Amato and Shani~\cite{amato2010highlevel} let RL switch between hand-written high-level strategies in the same game and beat its built-in AI.
Branavan \emph{et al.}~\cite{branavan2012manuals} guided Monte Carlo search in Freeciv, an open-source clone of \emph{Civilization~II}, with knowledge read from the game manual.
For \game{}, Athaillah \emph{et al.}~\cite{athaillah2019nsga} optimized where to place the buildings of a single city with a genetic algorithm.

Since 2024, work on the series has turned to LLM agents.
CivRealm~\cite{qi2024civrealm} builds a learning environment on Freeciv with a tensor interface for RL and a language interface for LLMs.
Its RL baselines are trained on mini-games of development, combat, and diplomacy.
In full games, neither its RL nor its LLM agents make much progress.
Digital Player~\cite{wang2024digitalplayer} builds LLM agents with memory and reflection in Unciv, an open-source clone of \emph{Civilization~V}.
Its agents negotiate with other players in natural language.
Terra Nova~\cite{mcinroe2025terranova} is a new environment inspired by \emph{Civilization~V} that combines several challenges of RL in one game.
Vox Deorum~\cite{chen2025voxdeorum} pairs an LLM strategist with the tactical AI of Vox Populi, a community overhaul of \emph{Civilization~V}.
The LLM decides the strategy, and the game AI executes it.
Over more than two thousand full games, the LLM strategists perform on par with the game AI alone.
Wins are too rare to compare such agents, so a follow-up benchmark trains a value estimator that scores their progress turn by turn~\cite{chen2026civbenchv}.
It names the missing comparison with human players as a limitation.
CivBench~\cite{andrews2026civbench} connects LLMs to the real \game{} through tool calls.
In its games, agents rarely query the global state on their own, and they do not carry out the plans they state.
None of these works trains a policy for \game{}, uses a balanced rule set, or compares with human players.

\subsection{Learning to Play Complex Games}

Learned policies have reached professional level in \emph{StarCraft~II}~\cite{vinyals2019alphastar}, \emph{Dota~2}~\cite{berner2019dota}, and \emph{Honor of Kings}~\cite{ye2020moba}, with compute far beyond one machine.
Three lines of work are closer to ours.

The first trains in a model of the game when the game itself is too slow or too closed for RL.
Liu \emph{et al.}~\cite{liu2022thoughtgame} train a \emph{StarCraft~II} agent in a hand-designed abstract model of the game and then continue training in the game.
With this model, about one hour of training on a single machine is enough to beat a strong built-in AI.
Pleines \emph{et al.}~\cite{pleines2022rocket} reimplement the physics of \emph{Rocket League}, align the reimplementation with the game, and transfer the trained policy.
We also train in a model of the game, but we do not train in the real game at all.
The trained policy then plays the real game without further training.

The second line takes demonstrations from a scripted agent when few human games exist.
Piterbarg \emph{et al.}~\cite{piterbarg2023nethack} imitate the strongest symbolic NetHack bot and then fine-tune with RL.
Their policy narrows the gap to the bot but does not close it.
Boney \emph{et al.}~\cite{boney2022oracle} distill an oracle planner into a policy.
For microRTS, Goodfriend~\cite{goodfriend2024microrts} reports that behavior cloning followed by RL fine-tuning is an efficient way to bootstrap agents.
Our pipeline follows this line, with a rule teacher written from the games of an experienced player.
In our setting, RL fine-tuning ends up ahead of the teacher (Section~\ref{sec:simresults}).

The third line compares agents with professional players.
Oh \emph{et al.}~\cite{oh2022bladesoul} evaluate fighting-game agents against professional players.
They first state the conditions of the comparison and then report the results.
We follow this order in Section~\ref{sec:human}.

\subsection{Build Orders and Generated Maps}

The closest problem in real-time strategy research is build-order optimization.
Kovarsky and Buro~\cite{kovarsky2006buildorder} defined it as reaching a target set of units and structures in the least time under resource constraints.
It has been approached by search~\cite{churchill2019robust} and by RL~\cite{tang2018buildorder}.
Our goal is wider, because it also involves where to found cities, how to plan their districts, and when to trigger boosts (Section~\ref{sec:task}).

Agents trained on a fixed set of levels can overfit to them.
Generated levels with held-out test levels have therefore become a standard way to measure generalization in RL~\cite{cobbe2020procgen,risi2020pcg}.
We likewise train on generated maps and test on maps not used in training.
In competitive strategy games, generated maps must also be fair.
Togelius \emph{et al.}~\cite{togelius2010starcraftmaps} search for \emph{StarCraft} maps that, among other objectives, share resources evenly between the players' bases.
The community map scripts we use pursue the same fairness by adjusting the land around each starting position.
We argue that this fairness also helps learning and evaluation (Section~\ref{sec:rules}).

%% file: sec/env.tex
\section{Task and Simulator}
\label{sec:env}

\subsection{The Balanced Rule Set}
\label{sec:rules}

We work under CCB with its companion mods (Table~\ref{tab:setting}), for three reasons.

The first and most important reason is that the balance mods even out starting positions, which makes the game suitable for training.
Under the original rules, the land around a starting position varies widely.
In a race to develop, the starting position then largely decides the outcome.
A turn count measured on such maps reflects the map more than the play.
Returns become a noisy learning signal, and many maps are needed to tell two policies apart.

Our map script uses the placement and balancing scripts of Better Balanced Starts (BBS), the predecessor of BBM.\footnote{Steam Workshop items 3601087897 (CCB Rich North--South map script) and 1958135962 (BBS).}
These scripts choose the starting positions and adjust the terrain and resources around them so that all players begin with similar food, production, and access to fresh water.
The achievement turn then becomes more comparable across maps.
A comparison on a single map also depends less on the starting position.

Second, expertise is specific to the rule set.
The rule teacher, the goal, and the professional players we compare with all presuppose these rules.

Third, the mods change the whole rule database and add mechanics through scripts.
A simulator written for the original rules would therefore not carry over.
Even the signature ability of the civilization we play differs from the original game.
Under CCB, as under BBG, Babylon receives a random Eureka, a boost toward a technology, for each library it builds.
Our simulator takes its rules and its maps from the modded game itself.

\begin{table}[t]
\centering
\caption{Game Setting}
\label{tab:setting}
\footnotesize
\begin{tabular}{@{}lp{0.74\columnwidth}@{}}
\toprule
Game & Version 1.0.12.68, \emph{Gathering Storm} rules, all official DLC \\
Mods & CCB 1.8 with its map pack and civilization expansion \\
Map & ``Rich North--South'' script, small ($70\times70$ hexes) \\
Speed, start & Online speed, Ancient era \\
Players & Two teams of three; we play Babylon (Hammurabi) \\
Other players & Built-in AI players, teammates and opponents alike \\
Other & No barbarians, nine city-states \\
\bottomrule
\end{tabular}
\end{table}

\subsection{Task}
\label{sec:task}

The player controls Babylon in a team game.
The goal is to hold the \emph{Combustion} technology, the \emph{Totalitarianism} civic, and three tank armies as early as possible.
An army is the largest formation of a unit type and is far stronger in combat than a single unit.
A tank army can be merged from three tanks or from smaller formations, built directly, or obtained by upgrading an army of older cavalry.
The score of a game is the achievement turn $T$, the first turn at whose end all three conditions hold.
Lower is better, and how the conditions are met is not restricted.
Below, Combustion and Totalitarianism are called the two prerequisites.

The goal is a comprehensive test of development.
The two prerequisites belong to the Modern era, in the middle-to-late part of the technology and civic trees.
Reaching them takes a large accumulated output of science and culture.
Districts, buildings, and units need production, and purchases and upgrades need gold.
Falling short in any of the four delays the goal.
Reaching the goal early draws on most of skilled peaceful play.
The player decides when and where to expand and how to place each city's districts for adjacency bonuses.
The player also manages builders, trade routes, purchases, and policy cards.
Technologies and civics become cheaper when the conditions of their boosts, called Eurekas and Inspirations, are met.
The goal also rewards planning ahead.
A common expert line prepares armies of older cavalry and a gold reserve, and upgrades the armies on the turn the two prerequisites complete.
Besides $T$, we record three milestone turns: when Combustion, Totalitarianism, and the third army are reached.

\subsection{Simulator}
\label{sec:sim}

The simulator plays one player's game in full, from cities, citizens, and production to research, districts, trade routes, policies, great people, and unit movement under fog of war.
We built it from the game's rule database and from tests of the game's mechanics.
The rule tables come from the gameplay database that the game writes out after loading its mods.
Most special abilities are stored there as data records, which the simulator interprets instead of coding each ability by hand.
The database does not say how the engine processes a turn.
Mechanics such as growth, cost escalation, production overflow, and line of sight were therefore determined by tests in the real game.

Maps come from the mod's own map script, which we run outside the game.
The balancing of starting positions therefore carries over.

Teammates, opponents, and city-states are not simulated as agents.
Their effect on our player is approximated by schedules taken from games in the real game.
Most of these games were played by our agents on the anchor map of Section~\ref{sec:human}.
The schedules cover era changes, the wonders, great people, and first achievements that other players claim, and the boosts that teammates share.
The simulator has no opponent units, so our player is never attacked.

\subsection{Agreement With the Real Game}
\label{sec:check}

An \emph{executor} lets an agent play the real game.
Every turn, it exports the visible state and rebuilds a simulator state from it.
The agent chooses among the options the simulator enumerates, and the executor sends each choice to the game.
The executor also keeps the real game to what the simulator models.
It removes the combat units of opponents that declare war, and it marks the teammates of a met opponent as met.
Our bridge to the game follows the tool-based design of CivBench~\cite{andrews2026civbench} and reuses protocol details from its open-source code.

The trained networks reach the goal in the real game about as early as on the test maps in the simulator (Section~\ref{sec:human}).

%% file: sec/method.tex
\section{Learning Method}
\label{sec:method}

\subsection{Decisions and Observations}
\label{sec:interface}

A turn of \game{} consists of many decisions.
The environment walks through the turn in a fixed order and stops wherever the player has a real choice.
Such choices include policy cards, research, each city's production and citizen management, purchases, and each unit's task.
There are 16 decision types in total.
An episode has 1{,}500--2{,}000 decisions.
A decision is a list of options, 15--30 on average and more than 100 in the largest cases, and the policy picks one.
Only legal options are listed, which amounts to invalid-action masking~\cite{huang2022masking}.
Units receive tasks instead of single steps.
For example, a settler is sent to a city site and a builder to a tile, and pathfinding is automatic.

The policy sees what a player sees: explored tiles, its own cities and units, city-states it has met, and its own global state (Table~\ref{tab:obs}).
City and global features include the yields of the previous three turns, which gives the feed-forward policy a short memory.
The numeric features of an option hold what the simulator can compute about it.
Examples are how many turns the option takes, which yields it adds, which boost it triggers, and what it costs.
All inputs are facts that a player could read off the interface or work out from the rules.
The supplementary material lists the decision types and all inputs.

\begin{table}[t]
\centering
\caption{Policy Inputs}
\label{tab:obs}
\footnotesize
\begin{tabular}{@{}lll@{}}
\toprule
Entity & Rows & Features \\
\midrule
Tile & explored tiles & 7 categorical, 27 numeric \\
City & own cities & 106 numeric; districts, buildings \\
Unit & own units & type; 16 numeric \\
City-state & those met & type; 9 numeric \\
Global & one & 95 numeric; state of every \\
 & & technology and civic; policies \\
Option & per decision & type; item; pointers to a tile, \\
 & & city, and unit; 56 numeric \\
\bottomrule
\end{tabular}
\end{table}

\subsection{Network}
\label{sec:net}

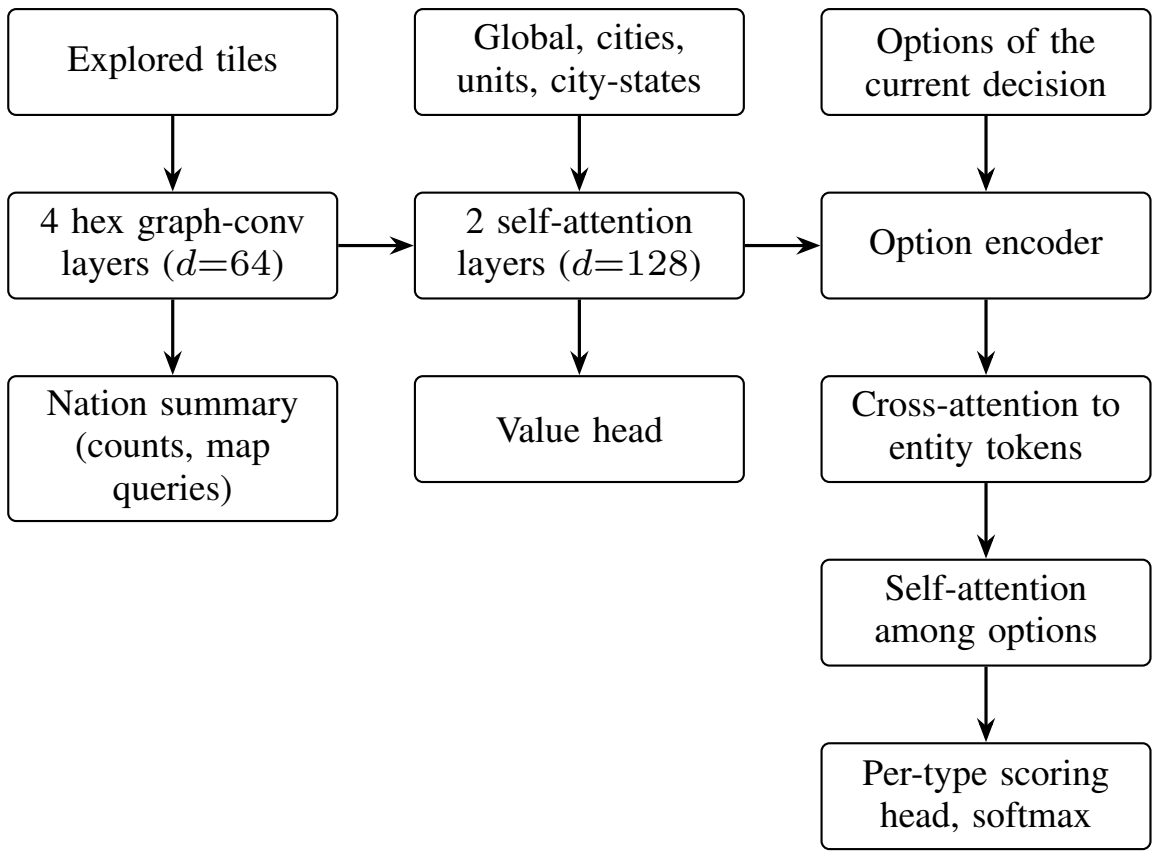
\begin{figure}[t]
\centering
\begin{tikzpicture}[font=\scriptsize,
  box/.style={draw, rounded corners=1.5pt, align=center, inner sep=2.5pt, minimum height=7mm, text width=20mm},
  arr/.style={-{Stealth[length=1.6mm]}, semithick}]
\node[box] (tiles) {Explored tiles};
\node[box, right=5mm of tiles] (ents) {Global, cities,\\units, city-states};
\node[box, right=5mm of ents] (opts) {Options of the\\current decision};
\node[box, below=5mm of tiles] (conv) {4 hex graph-conv\\layers ($d{=}64$)};
\node[box, below=5mm of ents] (trunk) {2 self-attention\\layers ($d{=}128$)};
\node[box, below=5mm of opts] (oenc) {Option encoder};
\node[box, below=5mm of oenc] (cross) {Cross-attention to\\entity tokens};
\node[box, below=5mm of cross] (self) {Self-attention\\among options};
\node[box, below=5mm of self] (head) {Per-type scoring\\head, softmax};
\node[box, below=5mm of conv] (nat) {Nation summary\\(counts, map queries)};
\node[box, below=5mm of trunk] (val) {Value head};
\draw[arr] (tiles) -- (conv);
\draw[arr] (ents) -- (trunk);
\draw[arr] (opts) -- (oenc);
\draw[arr] (conv) -- (trunk);
\draw[arr] (conv) -- (nat);
\draw[arr] (trunk) -- (oenc);
\draw[arr] (trunk) -- (val);
\draw[arr] (oenc) -- (cross);
\draw[arr] (cross) -- (self);
\draw[arr] (self) -- (head);
\end{tikzpicture}
\caption{Policy and value network.}
\label{fig:net}
\end{figure}

Fig.~\ref{fig:net} shows the network, which has 1.35M parameters.
Tiles pass through four graph-convolution layers on the hex grid~\cite{li2022gcn}, so each tile vector covers the area a city can work.
The global state, each city, each unit, and each city-state become tokens.
Each token includes the tile vector at its location, and two self-attention layers mix the tokens.
Attention and mean-pooling cannot count, and they blur the fact that a single good city site exists somewhere.
A \emph{nation summary} therefore adds sums over all units, districts, and buildings, and six learned queries over all tiles.

Each option is encoded from the fields in Table~\ref{tab:obs}, the vectors of the tile, city, and unit it points to, and the nation summary.
Options attend to the entity tokens and then to each other.
A linear read-out per decision type gives the score of each option.
Options that place the same item on different tiles share an additional score, which separates what to build from where.

\subsection{Rule Teacher}
\label{sec:teacher}

The rule teacher is a scripted agent that acts through the same decision interface.
It was written from four recorded games of an experienced player.
It follows research and civic orders arranged around boost conditions, an expansion schedule to eight cities, and production templates indexed by city and turn.
It also follows purchase tables and a military phase that prepares cavalry armies and upgrades them when the two prerequisites complete.
The teacher gives the pipeline a competent starting point and unlimited data, and it is the first baseline.

\subsection{Imitation}
\label{sec:bc}

The teacher first plays 2{,}000 games on training maps.
In three quarters of them, some of its parameters are jittered and a few percent of its decisions are replaced by random ones.
The recorded label remains the choice of the unperturbed teacher.
A network is trained from scratch on these decisions with a cross-entropy loss.
A fifth of each batch comes from three of the recorded human games.

Three rounds of dataset aggregation follow~\cite{ross2011dagger}.
In each round, the current network plays 900 games with noise injected into its choices~\cite{laskey2017dart}.
The teacher labels every visited state, and training continues on all data collected so far.
Table~\ref{tab:hyper} gives the settings.

\subsection{Reinforcement Learning}
\label{sec:rl}

The last imitation network is fine-tuned with proximal policy optimization (PPO)~\cite{schulman2017ppo}.
The return should order policies by $T$ alone.
Each turn that ends without the goal costs $c=0.01$, and the episode ends when the goal is reached.
A potential-based shaping term~\cite{ng1999shaping} is added:
\begin{equation}
r_t = -c\,[\text{goal not reached}] + \Phi(s_{t+1}) - \Phi(s_t),
\end{equation}
\begin{equation}
\Phi = 0.4\,p_{\text{tech}} + 0.4\,p_{\text{civic}} + 0.2\,p_{\text{army}} .
\end{equation}
Here $p_{\text{tech}}$ and $p_{\text{civic}}$ are the cost-weighted fractions of the research paths to Combustion and Totalitarianism that have been completed.
The army term $p_{\text{army}}$ averages the three best formations.
A tank counts $1/9$, a corps $4/9$, and an army $1$, and units that can still be upgraded into tanks count half.
These convex values keep single units from filling the term.
We set $\Phi$ to zero at the terminal state, so the undiscounted return of an episode is $-cT-\Phi(s_0)$.
Shaping therefore does not change which policy is optimal.

Each iteration plays 60 episodes in groups of four that start from the same map.
In the first 20 turns the four games are still in similar states, so the advantage uses the group's mean return as baseline.
Later decisions use generalized advantage estimation (GAE)~\cite{schulman2016gae}.
A small self-imitation term imitates the best episode of each group~\cite{oh2018sil}.

Each decision type has a target for its entropy, relative to the logarithm of its number of options.
Its coefficient is adjusted after every iteration, as in automatic temperature tuning~\cite{haarnoja2018sac}.

\begin{table}[t]
\centering
\caption{Training Settings}
\label{tab:hyper}
\footnotesize
\begin{tabular}{@{}ll@{}}
\toprule
\multicolumn{2}{@{}l}{\emph{Imitation}} \\
Teacher games; games per round & 2{,}000; 900 (3 rounds) \\
Steps; learning rate (initial training) & 30{,}000; $5\times10^{-4}$ \\
Steps; learning rate (each round) & 15{,}000; $2.5\times10^{-4}$ \\
Batch size & 128 \\
Logit noise $\sigma$ in aggregation games & 0, 0.02, 0.1, 0.3 \\
\midrule
\multicolumn{2}{@{}l}{\emph{Reinforcement learning}} \\
Episodes per iteration; workers & 60; 20 \\
Horizon & 130 turns \\
Epochs; minibatch & 2; 256 \\
Learning rate, policy; value head & $3\times10^{-5}$; $3\times10^{-4}$ \\
Clipping range of the probability ratio & $[0.8,\,1.28]$ \\
KL threshold for stopping the update & 0.005 \\
GAE $\lambda$ ($R$ = remaining turns) & $1-1/(0.3R)$, in $[0.9, 0.99]$ \\
Value-only iterations at the start & 8 \\
Self-imitation weight & 0.02 \\
Entropy targets (relative), by decision type & 0.1--0.5 \\
\bottomrule
\end{tabular}
\end{table}

Training runs on one desktop computer with an Intel Core i5-13600KF CPU (14 cores) and an NVIDIA RTX~4070 GPU.
On this machine, one core plays an episode in about 20\,s, whereas a program needs about two hours for the same game in the real game.
The imitation stage takes 5 hours.
The RL stage takes 38 hours for 1{,}000 iterations, or 60{,}000 episodes.

%% file: sec/experiments.tex
\section{Experiments in the Simulator}
\label{sec:experiments}

\subsection{Setup}
\label{sec:setup}

Generated maps are split by seed into 450 training maps, 100 validation maps, and 100 test maps.
The RL stage was run three times with different random seeds.
Each run is evaluated on the validation maps every ten iterations.
For each run, we select the checkpoint with the best result on the validation maps and report it on the test maps.

Each agent plays every map once.
The networks take the highest-scoring option at every decision, and the teacher is deterministic.
Agents are compared map by map, and differences are reported with the standard error of the paired difference.
Unless stated otherwise, the RL policy is the one from the first run.

\subsection{Does RL Improve on Its Teacher?}
\label{sec:simresults}

\begin{table}[t]
\centering
\caption{Achievement Turn $T$ and Mean Milestone Turns on the Test Maps}
\label{tab:main}
\footnotesize
\setlength{\tabcolsep}{3.2pt}
\begin{tabular}{@{}lccccccc@{}}
\toprule
 & \multicolumn{4}{c}{$T$} & \multicolumn{3}{c}{Milestone turn} \\
\cmidrule(lr){2-5}\cmidrule(lr){6-8}
Agent & Mean & Med. & Best & Worst & Comb. & Total. & Army \\
\midrule
Rule teacher & 85.1 & 85 & 76 & 98 & 81.3 & 85.0 & 82.7 \\
Imitation & 87.0 & 86 & 79 & 113 & 81.3 & 86.6 & 84.3 \\
Imitation + RL & 75.9 & 75 & 72 & 85 & 73.5 & 74.8 & 75.6 \\
\bottomrule
\multicolumn{8}{@{}p{0.97\columnwidth}@{}}{Comb.: Combustion. Total.: Totalitarianism. Army: third tank army.}
\end{tabular}
\end{table}

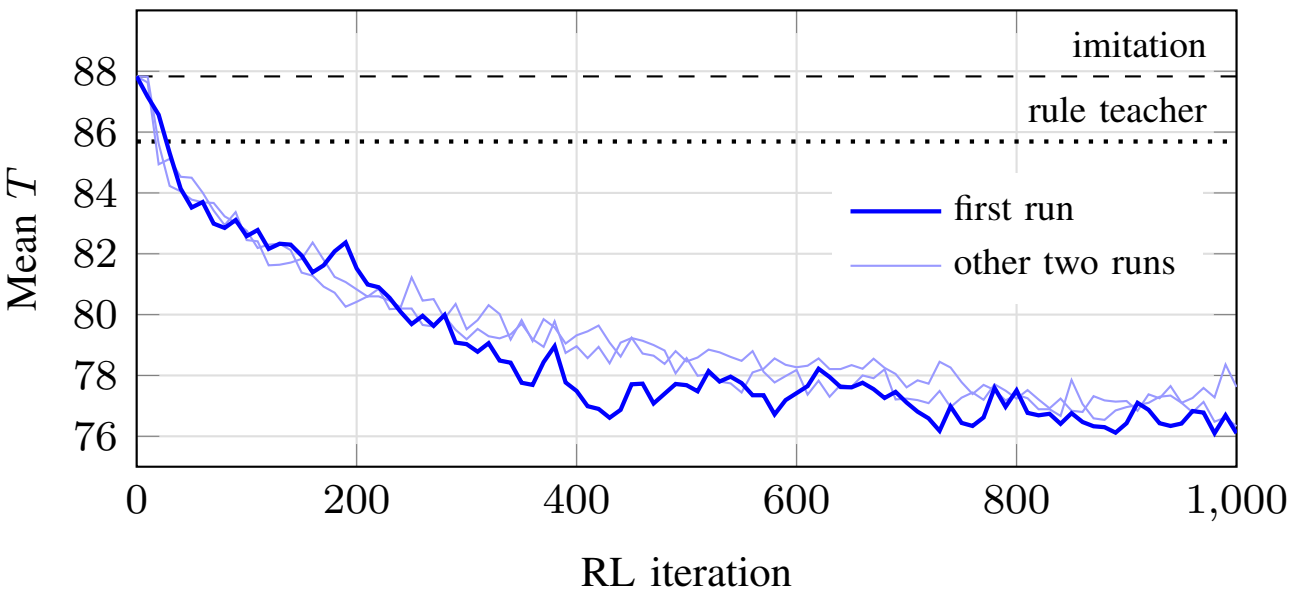
\begin{figure}[t]
\centering
\begin{tikzpicture}
\begin{axis}[
  width=\columnwidth, height=46mm,
  xlabel={RL iteration}, ylabel={Mean $T$},
  xmin=0, xmax=1000, ymin=75, ymax=90,
  xtick={0,200,400,600,800,1000}, ytick={76,78,80,82,84,86,88},
  tick label style={font=\footnotesize}, label style={font=\footnotesize},
  grid=major, grid style={gray!25},
  legend style={at={(0.97,0.5)}, anchor=east, font=\scriptsize, draw=none, fill=white},
  legend cell align=left,
]
\addplot[black, dashed, forget plot] coordinates {(0,87.83) (1000,87.83)};
\addplot[black, dotted, thick, forget plot] coordinates {(0,85.69) (1000,85.69)};
\addplot[blue!40, thin, forget plot] table[x=iter, y=T] {fig/e8s1_curve.dat};
\addplot[blue!40, thin, forget plot] table[x=iter, y=T] {fig/e8s2_curve.dat};
\addplot[blue, thick] table[x=iter, y=T] {fig/d4_curve.dat};
\addlegendentry{first run}
\addlegendimage{blue!40, thin}
\addlegendentry{other two runs}
\node[font=\scriptsize, anchor=south east] at (axis cs:990,87.83) {imitation};
\node[font=\scriptsize, anchor=south east] at (axis cs:990,85.69) {rule teacher};
\end{axis}
\end{tikzpicture}
\caption{Mean achievement turn on the validation maps during RL.}
\label{fig:curve}
\end{figure}

Table~\ref{tab:main} gives the results on the test maps.
The imitation network is $1.8\pm0.4$ turns slower than the teacher.
RL removes this deficit and goes far beyond it.
The RL policy reaches the goal $9.3\pm0.4$ turns earlier than the teacher and is faster on 99 of the 100 maps.
It is $11.1\pm0.5$ turns earlier than the imitation network it started from, and faster on every map.
The policies from the two other runs reach the goal on turns 75.8 and 76.7 on the test maps.
Over the three runs, the lead over the teacher is 8.5 to 9.3 turns.

Fig.~\ref{fig:curve} shows the course of training on the validation maps.
Each run overtakes the teacher within 40 iterations and then flattens.

\subsection{Which Parts of the Training Matter?}
\label{sec:noimit}

We repeated the RL stage from a randomly initialized network, with all other settings unchanged.
After 200 iterations, a fifth of the budget, this policy reaches the goal on none of the test maps within the horizon of 130 turns.
It reaches Combustion on 27 maps and Totalitarianism on two, and it fields no tank army.
It learns to expand, founding about 15 cities in training, but its research progress stops rising after 80 iterations.
Over the same 200 iterations, the policy that starts from imitation gains about six turns on the validation maps (Fig.~\ref{fig:curve}).

We also repeated the RL stage from the imitation network with plain PPO.
This run drops the group baseline, the self-imitation term, the entropy targets per decision type, and the asymmetric clipping range.
It reaches the goal on turn 76.7 on the test maps, within the range of the three runs of the full method.
Imitation is thus needed, whereas these four modifications bring no measurable gain.

\subsection{What Does RL Change?}

The teacher and the imitation network are held back by culture.
On 69 of the 100 test maps, Totalitarianism alone is the last condition the teacher meets.
The RL policy reaches Totalitarianism about ten turns earlier than the teacher and Combustion about eight turns earlier.
Its last condition is then usually the third army, which is the last or joint last condition on 88 maps.
The policy also founds about two cities fewer than the teacher, who follows the recorded human games.

\input{sec/ablation}

%% file: sec/ablation.tex
\subsection{Which Techniques Matter?}
\label{sec:ablation}

The goal is meant to test development comprehensively (Section~\ref{sec:task}).
To see which techniques carry the result, we take one technique at a time away from the trained policy.
Each variant replays the test maps and is compared with the unchanged policy map by map (Table~\ref{tab:ablation}).
The policy was not trained under these restrictions and cannot adapt its play to them.
The measured delays are therefore upper bounds on the value of each technique.

Boosts matter most.
Without the research progress granted by Eurekas and Inspirations, the goal is reached 14 turns later.
Trade routes and purchases with gold and faith are each worth six to seven turns.
Clearing features and choosing district tiles are each worth about three turns.
Assigning citizens by hand gains nothing over the automatic assignment of the game.
The city caps show a flat optimum.
A cap of five cities costs half a turn, a cap of four costs four turns, and a cap of three costs ten.

\begin{table}[t]
\centering
\caption{Technique Ablations on the Test Maps}
\label{tab:ablation}
\footnotesize
\setlength{\tabcolsep}{3pt}
\begin{tabular}{@{}lccc@{}}
\toprule
Variant & Mean $T$ & $\Delta T$ (s.e.) & S/E/F \\
\midrule
RL policy, unchanged & 75.85 & & \\
No Eurekas or Inspirations & 89.91 & $+14.06$ (0.36) & 100/0/0 \\
At most three cities & 85.92 & $+10.07$ (0.50) & 100/0/0 \\
No trade routes & 83.02 & $+7.17$ (0.33) & 100/0/0 \\
No purchases & 82.25 & $+6.40$ (0.35) & 100/0/0 \\
At most four cities & 79.73 & $+3.88$ (0.28) & 91/5/4 \\
No clearing or harvesting & 78.61 & $+2.76$ (0.20) & 88/8/4 \\
Districts on a random legal tile & 78.52 & $+2.67$ (0.26) & 84/8/8 \\
At most five cities & 76.34 & $+0.49$ (0.19) & 47/25/28 \\
Automatic citizen assignment & 75.86 & $+0.01$ (0.25) & 41/19/40 \\
\bottomrule
\multicolumn{4}{@{}p{0.97\columnwidth}@{}}{$\Delta T$: paired difference to the unchanged policy. S/E/F: maps on which a variant is slower, equal, or faster.}
\end{tabular}
\end{table}

\subsection{Where Does RL Gain on the Teacher?}
\label{sec:attribution}

\begin{table}[t]
\centering
\caption{Attribution by Type of Decision on the Test Maps}
\label{tab:attribution}
\footnotesize
\setlength{\tabcolsep}{4pt}
\begin{tabular}{@{}lcc@{}}
\toprule
 & Returned to & Taken from \\
Type of decision & the teacher & the policy \\
\midrule
Production & $+13.37$ (0.41) & $-5.44$ (0.35) \\
Builders & $+1.16$ (0.26) & $-0.66$ (0.25) \\
Purchases & $+1.07$ (0.22) & $+1.52$ (0.30) \\
Research and civics & $+0.80$ (0.23) & $+0.72$ (0.30) \\
Government and policy cards & $+0.75$ (0.22) & $+1.35$ (0.24) \\
Other decisions$^{a}$ & $+0.50$ (0.22) & $+0.14$ (0.26) \\
Settlers & $+0.44$ (0.28) & $-0.56$ (0.31) \\
Other units$^{b}$ & $+0.19$ (0.30) & $+0.73$ (0.35) \\
Traders & $+0.12$ (0.20) & $-0.25$ (0.18) \\
Citizen management & $+0.08$ (0.33) & $-0.39$ (0.27) \\
All types & $+9.29$ (0.38) & $-9.29$ (0.38) \\
\bottomrule
\multicolumn{3}{@{}p{0.97\columnwidth}@{}}{Paired differences in turns, with standard errors in parentheses. $^{a}$Great people, governors, envoys, pantheon, beliefs, and dedications. $^{b}$Military units, scouts, and great-people units.}
\end{tabular}
\end{table}

The RL policy and the rule teacher act through the same decision interface, so their decisions can be mixed (Table~\ref{tab:attribution}).
In one direction, we return one type of decision to the teacher and leave all others to the policy.
In the other, we take only one type from the policy and leave all others to the teacher.
Production decisions matter most in both directions.
Returning them to the teacher delays the goal by 13 turns, more than returning all decisions.
Taking only them from the policy brings the teacher forward by 5.4 turns, more than half of the policy's lead.
The teacher then also founds 5.8 cities instead of eight, because whether to build a settler is a production decision.
The contributions of the types do not add up.
Four types, among them purchases and policy cards, make the teacher slower when they alone are taken from the policy.
The policy learned them to fit its own production plan.

%% file: sec/human.tex
\section{Comparison With Professional Players}
\label{sec:human}

\subsection{Anchor Map}

Generated maps cannot be loaded into the game, so the comparison uses a map created in the game itself.
We created five candidate games with the setting of Table~\ref{tab:setting} and saved each on turn~1.
We chose the candidate on which an earlier version of the policy was closest in the simulator to its median on the test maps.

\subsection{Conditions}

Four professional players took part.
They are members of Mandate of Heaven, a team that finished in the top four of the CWC in 2026.
The four players also play under CCB.
They took part voluntarily and agreed to the use of their results.
Each received the turn-1 save and played with the mod set of Table~\ref{tab:setting} toward the goal of Section~\ref{sec:task}.
Each played the map once and had not seen it before.
They were asked not to reload saves, not to trade with the AI players, and not to start wars.

The RL policy plays the same save through the executor of Section~\ref{sec:check}.
The players were told to play under the same rules.
In their games, the AI players did not interfere with their development.
The policy played three games, one with the highest-scoring option at every decision and two with Gaussian noise of standard deviation 0.02 added to the scores.
The imitation network played one game.
The RL policy also played one game without noise on each of two other candidate maps.

\subsection{Results}

\begin{table}[t]
\centering
\caption{Achievement Turn $T$ in the Real Game and on the Test Maps}
\label{tab:anchor}
\footnotesize
\begin{tabular}{@{}lll@{}}
\toprule
Player & Map & $T$ \\
\midrule
\multicolumn{3}{@{}l}{\emph{Real game}} \\
Professional players (4 players) & anchor map & 75, 75, 77, 78 \\
Imitation + RL (3 games) & anchor map & 75, 76, 76 \\
Imitation + RL (2 games) & two other maps & 75, 77 \\
Imitation (1 game) & anchor map & 87 \\
Rule teacher (1 game) & anchor map & 88 \\
\midrule
\multicolumn{3}{@{}l}{\emph{Simulator}} \\
Imitation + RL & 100 test maps & mean 75.9 \\
Imitation & 100 test maps & mean 87.0 \\
Rule teacher & 100 test maps & mean 85.1 \\
\bottomrule
\end{tabular}
\end{table}

Table~\ref{tab:anchor} gives the results.
On the anchor map, the four professional players reach the goal on turns 75 to 78.
The RL policy reaches it on turns 75 to 76.
Its results thus lie within the range of the professional players.
The imitation network needs 87 turns and the rule teacher 88.
RL fine-tuning is therefore worth about eleven turns in the real game, as on the test maps.

The policy reaches the goal in a different way from the professional players.
It founds six cities, and they found nine to eleven.
It completes Totalitarianism no later than any of the four players.
Its Combustion turns lie within their range.

The results in the real game match those in the simulator.
Over its five games on three maps, the RL policy needs 75 to 77 turns in the real game, close to its mean on the test maps.
The game of the imitation network equals its mean on the test maps.

%% file: sec/conclusion.tex
\section{Discussion and Conclusion}
\label{sec:conclusion}

The results concern one civilization, one map script, and the development phase of a team game without hostile interaction.
The comparison with professional players rests on one map and four players.

Some findings may interest players.
The RL policy founds about six cities.
The teacher, like the recorded human games, founds eight, and the professional players found nine to eleven.
Capping the policy at five cities costs only half a turn.
Its lead over the teacher depends most on what its cities produce and in which order.
Assigning citizens by hand, in contrast, gains nothing over the automatic assignment.

We presented a simulator of \game{} under the CCB rule set and a pipeline from a rule teacher through imitation to RL.
We compared the resulting policy with professional players on a map created in the real game.
The balanced starting positions of the rule set made the achievement turn usable as a training signal.
The practice of competitive players gave us both the goal and the standard to measure against.
On the test maps, the RL policy reaches the goal 9.3 turns earlier than its rule teacher.
In the real game, it approaches the level of professional players on this goal.
Future work includes more civilizations, opponents that act, and later phases of the game.
The policy could also serve as the execution module to which hybrid LLM agents for the series delegate~\cite{chen2025voxdeorum}.

%% file: sec/supplement.tex
\begin{center}
{\large\bfseries Supplementary Material}
\end{center}
\setcounter{section}{0}\renewcommand{\thesection}{S\arabic{section}}
\setcounter{table}{0}\renewcommand{\thetable}{S\arabic{table}}
\renewcommand{\paragraph}[1]{\par\smallskip\noindent\textbf{#1}\enspace}
\section{Decision Types}

Table~\ref{tab:kinds} lists the 16 decision types.
Every decision is a list of legal options, and the policy picks one.
The entropy target of a type is given relative to the logarithm of its number of options.
For a type marked ``raise'', the entropy coefficient is positive and grows while the entropy is below the target.
For a type marked ``lower'', the coefficient is negative and grows in magnitude while the entropy is above the target.
The coefficient is adjusted once per iteration with step 0.005 and is bounded by 0.002 for ``raise'' and 0.05 for ``lower''.

\begin{table}[h]
\centering
\caption{Decision types and their entropy targets}
\label{tab:kinds}
\small
\begin{tabular}{@{}llc@{}}
\toprule
Type & What is decided & Entropy target \\
\midrule
Government & which government to adopt & 0.10, raise \\
Policy swap & whether to change policy cards this turn & 0.30, lower \\
Policy & which card to place in a slot & 0.15, raise \\
Research & which technology to research & 0.20, lower \\
Civic & which civic to research & 0.10, raise \\
Pantheon & which pantheon belief to choose & 0.10, raise \\
Belief & which religious belief to choose & 0.10, raise \\
Governor & which governor to appoint, promote, or move & 0.10, raise \\
Dedication & which era dedication to choose & 0.10, raise \\
Wonder choice & a three-way choice added by the mod for one wonder & 0.10, raise \\
Great person & recruit, patronize, or pass on a great person & 0.10, raise \\
Envoy & which city-state receives an envoy & 0.10, raise \\
Unit & the task of a unit (settle, improve, trade, move, merge, upgrade) & 0.50, lower \\
Production & what a city produces and on which tile & 0.15, raise \\
Purchase & what to buy with gold or faith & 0.10, raise \\
Citizens & the focus of a city or a plan of locked tiles & 0.10, lower \\
\bottomrule
\end{tabular}
\end{table}

\section{Policy Inputs}

The names below are the identifiers used in the code.
Tiles, cities, units, and city-states each form one row per entity.
The state of every technology and civic is given by five values: \texttt{done}, \texttt{boosted}, \texttt{progress}, \texttt{boost\_cond}, and \texttt{available}.
Each option has 56 numeric features.
The first 17 depend on the decision type (for example cost, turns to complete, adjacency bonus of the tile).
Ten describe what the option achieves toward boosts and toward the goal.
Sixteen give further quantities that an experienced player would work out, such as how many tiles a builder could still improve.
Thirteen state rule facts about the item, such as what a technology unlocks.

\input{sec/supp_features}

\section{Training Details}

\paragraph{Imitation.}
The teacher plays 2{,}000 games on the training maps.
In three quarters of them, a few of its rule parameters are changed at random and 1--4\% of its production, research, civic, and purchase decisions are replaced by random legal options.
The label is always the choice of the unperturbed teacher.
The network is trained with AdamW (weight decay $10^{-4}$), batch size 128, for 30{,}000 steps at learning rate $5\times10^{-4}$.
Decisions in which the teacher changes something, as opposed to continuing, and decisions after turn 70 are weighted twice.
A fifth of each batch comes from three recorded human games.
In each of the three aggregation rounds, the current network plays 900 games.
Gaussian noise with standard deviation 0, 0.02, 0.1, or 0.3 is added to its scores, and in a fifth of the games it takes its second choice with probability 4\% or 8\% in production and purchase decisions between turns 20 and 70.
Training then continues for 15{,}000 steps at learning rate $2.5\times10^{-4}$ on all data, with the newest round weighted twice.

\paragraph{Reinforcement learning.}
The policy and the value head are trained with Adam at the learning rates of Table~III of the paper.
Returns are undiscounted.
Rollouts for the next iteration are collected while the learner updates, and the resulting off-policy data are corrected with importance weights truncated at 2.
The value loss is not propagated into the shared trunk.
The self-imitation term is applied to all decision types except unit and purchase decisions.

\section{Game Setting}

Game version 1.0.12.68 with the \emph{Gathering Storm} rules and all official downloadable content.
Mods: CCB~1.8, CCB map~1.2.0, CCB Rich North--South map~1.42, CCB river map pack~2.1, CCB civilization expansion~2.0, CCB compatibility~1.16.
Lobby settings: map size Small, Online speed, Ancient start, no barbarians, nine city-states, no turn timer.
Teams: Babylon (Hammurabi), Persia (Nader Shah), and Byzantium (Theodora) against France (Eleanor of Aquitaine), Kongo (Nzinga Mbande), and Khmer (Jayavarman~VII).

\section{Further Results}

\paragraph{Validation maps.}
On the 100 validation maps, the rule teacher reaches the goal on turn 85.7 on average, the imitation network on turn 87.8, and the selected RL checkpoint on turn 76.1.
The last checkpoint of the run reaches the same 76.1.

%% file: sec/supp_features.tex
\paragraph{Tile, categorical (7)}
\texttt{terrain}, \texttt{feature}, \texttt{resource}, \texttt{improvement}, \texttt{district}, \texttt{wonder}, \texttt{route}.

\paragraph{Tile, numeric (27)}
\texttt{dx}, \texttt{dy}, \texttt{hills}, \texttt{mountain}, \texttt{water}, \texttt{lake}, \texttt{coastal}, \texttt{fresh}, \texttt{river}, \texttt{natural\_wonder}, \texttt{appeal}, \texttt{own\_mine}, \texttt{own\_ally}, \texttt{own\_enemy}, \texttt{own\_cs}, \texttt{worked}, \texttt{pillaged}, \texttt{goody}, \texttt{visible}, \texttt{food}, \texttt{production}, \texttt{gold}, \texttt{science}, \texttt{culture}, \texttt{faith}, \texttt{dist\_city}, \texttt{in\_ring}.

\paragraph{City, numeric (106)}
\texttt{dx}, \texttt{dy}, \texttt{capital}, \texttt{pop}, \texttt{food\_frac}, \texttt{housing\_left}, \texttt{amenities\_left}, \texttt{food}, \texttt{production}, \texttt{gold}, \texttt{science}, \texttt{culture}, \texttt{faith}, \texttt{prod\_frac}, \texttt{has\_production}, \texttt{districts}, \texttt{plots}, \texttt{loyalty}, \texttt{governor}, \texttt{coastal}, \texttt{founded\_ago}, \texttt{gw\_free}, \texttt{gw\_total}, \texttt{bld\_city\_center}, \texttt{bld\_campus}, \texttt{bld\_theater}, \texttt{bld\_commercial\_hub}, \texttt{bld\_harbor}, \texttt{bld\_industrial\_zone}, \texttt{bld\_holy\_site}, \texttt{bld\_encampment}, \texttt{bld\_entertainment\_complex}, \texttt{bld\_water\_entertainment\_complex}, \texttt{bld\_government}, \texttt{bld\_diplomatic\_quarter}, \texttt{bld\_aerodrome}, \texttt{prod\_food}, \texttt{prod\_production}, \texttt{prod\_gold}, \texttt{prod\_science}, \texttt{prod\_culture}, \texttt{prod\_faith}, \texttt{prod\_gpp}, \texttt{prod\_gp\_class}, \texttt{prod\_gw\_slots}, \texttt{prod\_housing}, \texttt{prod\_amenities}, \texttt{prod\_maintenance}, \texttt{prod\_is\_wonder}, \texttt{prod\_is\_district}, \texttt{prod\_is\_unit}, \texttt{prod\_is\_project}, \texttt{prod\_settler}, \texttt{prod\_builder}, \texttt{prod\_trader}, \texttt{prod\_military}, \texttt{prod\_religious}, \texttt{prod\_era}, \texttt{prod\_turns}, \texttt{prod\_formation}, \texttt{prod\_army}, \texttt{pop\_turns}, \texttt{h1\_food}, \texttt{h1\_production}, \texttt{h1\_gold}, \texttt{h1\_science}, \texttt{h1\_culture}, \texttt{h1\_faith}, \texttt{h1\_food\_stock}, \texttt{h2\_food}, \texttt{h2\_production}, \texttt{h2\_gold}, \texttt{h2\_science}, \texttt{h2\_culture}, \texttt{h2\_faith}, \texttt{h2\_food\_stock}, \texttt{h3\_food}, \texttt{h3\_production}, \texttt{h3\_gold}, \texttt{h3\_science}, \texttt{h3\_culture}, \texttt{h3\_faith}, \texttt{h3\_food\_stock}, \texttt{prev\_food}, \texttt{prev\_production}, \texttt{prev\_gold}, \texttt{prev\_science}, \texttt{prev\_culture}, \texttt{prev\_faith}, \texttt{prev\_gpp}, \texttt{prev\_gp\_class}, \texttt{prev\_gw\_slots}, \texttt{prev\_housing}, \texttt{prev\_amenities}, \texttt{prev\_maintenance}, \texttt{prev\_is\_wonder}, \texttt{prev\_is\_district}, \texttt{prev\_is\_unit}, \texttt{prev\_is\_project}, \texttt{prev\_settler}, \texttt{prev\_builder}, \texttt{prev\_trader}, \texttt{prev\_military}, \texttt{prev\_religious}, \texttt{prev\_era}, \texttt{prod\_changed}.

\paragraph{Unit, numeric (16)}
\texttt{dx}, \texttt{dy}, \texttt{moves}, \texttt{charges}, \texttt{has\_dest}, \texttt{busy}, \texttt{damage}, \texttt{military}, \texttt{civilian}, \texttt{dest\_dx}, \texttt{dest\_dy}, \texttt{formation}, \texttt{level}, \texttt{xp}, \texttt{tank\_seed}, \texttt{tank}.

\paragraph{Global, numeric (95)}
\texttt{turn}, \texttt{world\_era}, \texttt{player\_era}, \texttt{era\_score}, \texttt{to\_golden}, \texttt{to\_dark}, \texttt{golden}, \texttt{dark}, \texttt{gold}, \texttt{gold\_rate}, \texttt{faith}, \texttt{faith\_rate}, \texttt{science}, \texttt{culture}, \texttt{production}, \texttt{cities}, \texttt{pop}, \texttt{trade\_cap}, \texttt{trade\_used}, \texttt{envoys}, \texttt{titles}, \texttt{techs}, \texttt{civics}, \texttt{climate}, \texttt{religion}, \texttt{pantheon}, \texttt{gp\_ready}, \texttt{gp\_general\_prog}, \texttt{gp\_general\_rate}, \texttt{gp\_admiral\_prog}, \texttt{gp\_admiral\_rate}, \texttt{gp\_engineer\_prog}, \texttt{gp\_engineer\_rate}, \texttt{gp\_merchant\_prog}, \texttt{gp\_merchant\_rate}, \texttt{gp\_prophet\_prog}, \texttt{gp\_prophet\_rate}, \texttt{gp\_scientist\_prog}, \texttt{gp\_scientist\_rate}, \texttt{gp\_writer\_prog}, \texttt{gp\_writer\_rate}, \texttt{gp\_artist\_prog}, \texttt{gp\_artist\_rate}, \texttt{gp\_musician\_prog}, \texttt{gp\_musician\_rate}, \texttt{civic\_turns}, \texttt{research\_turns}, \texttt{general\_era}, \texttt{general\_goal}, \texttt{iron\_rate}, \texttt{oil\_rate}, \texttt{gp\_general\_turns}, \texttt{gp\_general\_rival}, \texttt{gp\_admiral\_turns}, \texttt{gp\_admiral\_rival}, \texttt{gp\_engineer\_turns}, \texttt{gp\_engineer\_rival}, \texttt{gp\_merchant\_turns}, \texttt{gp\_merchant\_rival}, \texttt{gp\_prophet\_turns}, \texttt{gp\_prophet\_rival}, \texttt{gp\_scientist\_turns}, \texttt{gp\_scientist\_rival}, \texttt{gp\_writer\_turns}, \texttt{gp\_writer\_rival}, \texttt{gp\_artist\_turns}, \texttt{gp\_artist\_rival}, \texttt{gp\_musician\_turns}, \texttt{gp\_musician\_rival}, \texttt{h1\_food}, \texttt{h1\_production}, \texttt{h1\_gold}, \texttt{h1\_science}, \texttt{h1\_culture}, \texttt{h1\_faith}, \texttt{h1\_gold\_stock}, \texttt{h1\_faith\_stock}, \texttt{h2\_food}, \texttt{h2\_production}, \texttt{h2\_gold}, \texttt{h2\_science}, \texttt{h2\_culture}, \texttt{h2\_faith}, \texttt{h2\_gold\_stock}, \texttt{h2\_faith\_stock}, \texttt{h3\_food}, \texttt{h3\_production}, \texttt{h3\_gold}, \texttt{h3\_science}, \texttt{h3\_culture}, \texttt{h3\_faith}, \texttt{h3\_gold\_stock}, \texttt{h3\_faith\_stock}, \texttt{research\_changed}, \texttt{civic\_changed}.

\paragraph{Global, value-head inputs (10)}
\texttt{s}, \texttt{tech}, \texttt{civic}, \texttt{science}, \texttt{culture}, \texttt{production}, \texttt{pop}, \texttt{to\_checkpoint}, \texttt{checkpoint\_w}, \texttt{turns\_left}.

\paragraph{City-state, numeric (9)}
\texttt{dx}, \texttt{dy}, \texttt{met}, \texttt{mine}, \texttt{top\_other}, \texttt{suz\_mine}, \texttt{suz\_ally}, \texttt{suz\_enemy}, \texttt{dist}.

\paragraph{Item, static properties (22)}
\texttt{food}, \texttt{production}, \texttt{gold}, \texttt{science}, \texttt{culture}, \texttt{faith}, \texttt{gpp}, \texttt{gp\_class}, \texttt{gw\_slots}, \texttt{housing}, \texttt{amenities}, \texttt{maintenance}, \texttt{is\_wonder}, \texttt{is\_district}, \texttt{is\_unit}, \texttt{is\_project}, \texttt{settler}, \texttt{builder}, \texttt{trader}, \texttt{military}, \texttt{religious}, \texttt{era}.

%% file: main.bbl
\begin{thebibliography}{10}
\providecommand{\url}[1]{#1}
\csname url@samestyle\endcsname
\providecommand{\newblock}{\relax}
\providecommand{\bibinfo}[2]{#2}
\providecommand{\BIBentrySTDinterwordspacing}{\spaceskip=0pt\relax}
\providecommand{\BIBentryALTinterwordstretchfactor}{4}
\providecommand{\BIBentryALTinterwordspacing}{\spaceskip=\fontdimen2\font plus
\BIBentryALTinterwordstretchfactor\fontdimen3\font minus
  \fontdimen4\font\relax}
\providecommand{\BIBforeignlanguage}[2]{{%
\expandafter\ifx\csname l@#1\endcsname\relax
\typeout{** WARNING: IEEEtran.bst: No hyphenation pattern has been}%
\typeout{** loaded for the language `#1'. Using the pattern for}%
\typeout{** the default language instead.}%
\else
\language=\csname l@#1\endcsname
\fi
#2}}
\providecommand{\BIBdecl}{\relax}
\BIBdecl

\bibitem{qi2024civrealm}
S.~Qi, S.~Chen, Y.~Li, X.~Kong, J.~Wang, B.~Yang, P.~Wong, Y.~Zhong, X.~Zhang,
  Z.~Zhang, N.~Liu, W.~Wang, Y.~Yang, and S.-C. Zhu, ``{CivRealm}: A learning
  and reasoning odyssey in {Civilization} for decision-making agents,'' in
  \emph{Proc. Int. Conf. Learn. Represent. (ICLR)}, 2024.

\bibitem{wang2024digitalplayer}
J.~Wang, K.~Wang, S.~Lin, R.~Wu, B.~Xu, L.~Jiang, S.~Zhao, R.~Zhu, H.~Liu,
  Z.~Hu, Z.~Fan, L.~Li, T.~Lyu, and C.~Fan, ``Digital player: Evaluating large
  language models based human-like agent in games,'' in \emph{Adv. Neural Inf.
  Process. Syst. (NeurIPS), Datasets and Benchmarks Track}, 2024,
  arXiv:2502.20807.

\bibitem{mcinroe2025terranova}
T.~McInroe, ``{Terra Nova}: A comprehensive challenge environment for
  intelligent agents,'' \emph{arXiv preprint arXiv:2511.15378}, 2025.

\bibitem{chen2025voxdeorum}
J.~Chen, S.~Cheng, C.~Gurkan, R.~Lay, and M.~Salahuddin, ``{Vox Deorum}: A
  hybrid {LLM} architecture for {4X} / grand strategy game {AI} -- lessons from
  {Civilization V},'' \emph{arXiv preprint arXiv:2512.18564}, 2025.

\bibitem{chen2026civbenchv}
J.~Chen, S.~Cheng, C.~Gurkan, and M.~Lin, ``{CivBench}: Progress-based
  evaluation for {LLMs}' strategic decision-making in {Civilization V},'' in
  \emph{Proc. Conf. Lang. Model. (COLM)}, 2026, arXiv:2604.07733.

\bibitem{andrews2026civbench}
A.~T.~D. Andrews, L.~Wilkinson, J.~Heagerty, H.~Coppock, J.~N. Foerster, and
  R.~P. Costa, ``{CivBench}: A long-horizon benchmark for tool-mediated agents
  in {Civilization VI},'' in \emph{Adv. Neural Inf. Process. Syst. (NeurIPS),
  Evaluations and Datasets Track}, 2026, arXiv:2609.02459.

\bibitem{vinyals2019alphastar}
O.~Vinyals \emph{et~al.}, ``Grandmaster level in {StarCraft II} using
  multi-agent reinforcement learning,'' \emph{Nature}, vol. 575, pp. 350--354,
  2019.

\bibitem{berner2019dota}
C.~Berner \emph{et~al.}, ``{Dota 2} with large scale deep reinforcement
  learning,'' \emph{arXiv preprint arXiv:1912.06680}, 2019.

\bibitem{ye2020moba}
D.~Ye \emph{et~al.}, ``Mastering complex control in {MOBA} games with deep
  reinforcement learning,'' in \emph{Proc. AAAI Conf. Artif. Intell.}, vol.~34,
  2020, pp. 6672--6679.

\bibitem{oh2022bladesoul}
I.~Oh, S.~Rho, S.~Moon, S.~Son, H.~Lee, and J.~Chung, ``Creating pro-level {AI}
  for a real-time fighting game using deep reinforcement learning,'' \emph{IEEE
  Trans. Games}, vol.~14, no.~2, pp. 212--220, 2022.

\bibitem{liu2022thoughtgame}
R.-Z. Liu, H.~Guo, X.~Ji, Y.~Yu, Z.-J. Pang, Z.~Xiao, Y.~Wu, and T.~Lu,
  ``Efficient reinforcement learning for {StarCraft} by abstract forward models
  and transfer learning,'' \emph{IEEE Trans. Games}, vol.~14, no.~2, pp.
  294--307, 2022.

\bibitem{pleines2022rocket}
M.~Pleines \emph{et~al.}, ``On the verge of solving {Rocket League} using deep
  reinforcement learning and sim-to-sim transfer,'' in \emph{Proc. IEEE Conf.
  Games (CoG)}, 2022, pp. 253--260.

\bibitem{wender2008civ4}
S.~Wender and I.~Watson, ``Using reinforcement learning for city site selection
  in the turn-based strategy game {Civilization IV},'' in \emph{Proc. IEEE
  Symp. Comput. Intell. Games (CIG)}, 2008, pp. 372--377.

\bibitem{amato2010highlevel}
C.~Amato and G.~Shani, ``High-level reinforcement learning in strategy games,''
  in \emph{Proc. Int. Conf. Auton. Agents Multiagent Syst. (AAMAS)}, 2010, pp.
  75--82.

\bibitem{branavan2012manuals}
S.~R.~K. Branavan, D.~Silver, and R.~Barzilay, ``Learning to win by reading
  manuals in a {Monte-Carlo} framework,'' \emph{J. Artif. Intell. Res.},
  vol.~43, pp. 661--704, 2012.

\bibitem{athaillah2019nsga}
I.~Athaillah, S.~M.~S. Nugroho, and M.~Hariadi, ``{NSGA-II} for city building
  placement optimization in the turn-based game {Civilization VI},'' in
  \emph{Proc. Int. Conf. Inf. Commun. Technol. Syst. (ICTS)}, 2019, pp. 60--64.

\bibitem{piterbarg2023nethack}
U.~Piterbarg, L.~Pinto, and R.~Fergus, ``{NetHack} is hard to hack,'' in
  \emph{Adv. Neural Inf. Process. Syst. (NeurIPS)}, vol.~36, 2023.

\bibitem{boney2022oracle}
R.~Boney, A.~Ilin, J.~Kannala, and J.~Sepp{\"a}nen, ``Learning to play
  imperfect-information games by imitating an oracle planner,'' \emph{IEEE
  Trans. Games}, vol.~14, no.~2, pp. 262--272, 2022.

\bibitem{goodfriend2024microrts}
S.~Goodfriend, ``A competition winning deep reinforcement learning agent in
  {microRTS},'' in \emph{Proc. IEEE Conf. Games (CoG)}, 2024.

\bibitem{kovarsky2006buildorder}
A.~Kovarsky and M.~Buro, ``A first look at build-order optimization in
  real-time strategy games,'' in \emph{Proc. GAME-ON Conf.}, 2006, pp. 60--64.

\bibitem{churchill2019robust}
D.~Churchill, M.~Buro, and R.~Kelly, ``Robust continuous build-order
  optimization in {StarCraft},'' in \emph{Proc. IEEE Conf. Games (CoG)}, 2019.

\bibitem{tang2018buildorder}
Z.~Tang, D.~Zhao, Y.~Zhu, and P.~Guo, ``Reinforcement learning for build-order
  production in {StarCraft II},'' in \emph{Proc. Int. Conf. Inf. Sci. Technol.
  (ICIST)}, 2018, pp. 153--158.

\bibitem{cobbe2020procgen}
K.~Cobbe, C.~Hesse, J.~Hilton, and J.~Schulman, ``Leveraging procedural
  generation to benchmark reinforcement learning,'' in \emph{Proc. Int. Conf.
  Mach. Learn. (ICML)}, ser. PMLR, vol. 119, 2020, pp. 2048--2056.

\bibitem{risi2020pcg}
S.~Risi and J.~Togelius, ``Increasing generality in machine learning through
  procedural content generation,'' \emph{Nature Mach. Intell.}, vol.~2, no.~8,
  pp. 428--436, 2020.

\bibitem{togelius2010starcraftmaps}
J.~Togelius, M.~Preuss, N.~Beume, S.~Wessing, J.~Hagelb{\"a}ck, and G.~N.
  Yannakakis, ``Multiobjective exploration of the {StarCraft} map space,'' in
  \emph{Proc. IEEE Conf. Comput. Intell. Games (CIG)}, 2010, pp. 265--272.

\bibitem{huang2022masking}
S.~Huang and S.~Onta{\~n}{\'o}n, ``A closer look at invalid action masking in
  policy gradient algorithms,'' in \emph{Proc. Int. FLAIRS Conf.}, vol.~35,
  2022.

\bibitem{li2022gcn}
W.~Li, H.~He, C.-H. Hsueh, and K.~Ikeda, ``Graph convolutional networks for
  turn-based strategy games,'' in \emph{Proc. Int. Conf. Agents Artif. Intell.
  (ICAART)}, vol.~2, 2022, pp. 552--561.

\bibitem{ross2011dagger}
S.~Ross, G.~J. Gordon, and J.~A. Bagnell, ``A reduction of imitation learning
  and structured prediction to no-regret online learning,'' in \emph{Proc. Int.
  Conf. Artif. Intell. Statist. (AISTATS)}, 2011, pp. 627--635.

\bibitem{laskey2017dart}
M.~Laskey, J.~Lee, R.~Fox, A.~Dragan, and K.~Goldberg, ``{DART}: Noise
  injection for robust imitation learning,'' in \emph{Proc. Conf. Robot Learn.
  (CoRL)}, 2017, pp. 143--156.

\bibitem{schulman2017ppo}
J.~Schulman, F.~Wolski, P.~Dhariwal, A.~Radford, and O.~Klimov, ``Proximal
  policy optimization algorithms,'' \emph{arXiv preprint arXiv:1707.06347},
  2017.

\bibitem{ng1999shaping}
A.~Y. Ng, D.~Harada, and S.~Russell, ``Policy invariance under reward
  transformations: Theory and application to reward shaping,'' in \emph{Proc.
  Int. Conf. Mach. Learn. (ICML)}, 1999, pp. 278--287.

\bibitem{schulman2016gae}
J.~Schulman, P.~Moritz, S.~Levine, M.~I. Jordan, and P.~Abbeel,
  ``High-dimensional continuous control using generalized advantage
  estimation,'' in \emph{Proc. Int. Conf. Learn. Represent. (ICLR)}, 2016.

\bibitem{oh2018sil}
J.~Oh, Y.~Guo, S.~Singh, and H.~Lee, ``Self-imitation learning,'' in
  \emph{Proc. Int. Conf. Mach. Learn. (ICML)}, 2018, pp. 3878--3887.

\bibitem{haarnoja2018sac}
T.~Haarnoja, A.~Zhou, P.~Abbeel, and S.~Levine, ``Soft actor-critic: Off-policy
  maximum entropy deep reinforcement learning with a stochastic actor,'' in
  \emph{Proc. Int. Conf. Mach. Learn. (ICML)}, 2018, pp. 1861--1870.

\end{thebibliography}
